\documentclass{article}

\usepackage{lscape}
\usepackage{color,soul}

\usepackage{arxiv}
\usepackage[super]{cite}
\usepackage[utf8]{inputenc} % allow utf-8 input
\usepackage[T1]{fontenc}    % use 8-bit T1 fonts
\usepackage{hyperref}       % hyperlinks
\usepackage{url}            % simple URL typesetting
\usepackage{booktabs}       % professional-quality tables
\usepackage{amsfonts}       % blackboard math symbols
\usepackage{nicefrac}       % compact symbols for 1/2, etc.
\usepackage{microtype}      % microtypography
\usepackage{graphicx}
\usepackage{doi}
\newcommand{\headeright}{}

\title{A Multiclass Dataset for Coronary Artery Segmentation with Segment-Level Anatomical Labels}

\author{
    César Acebes\textsuperscript{1,2,*}, 
    Abdel Hakim Moustafa\textsuperscript{1,3},
    Maite Garcia\textsuperscript{2}, 
    Adrian Galdran\textsuperscript{2},
    Oscar Camara\textsuperscript{2} \\[2ex]
    \small \textsuperscript{1} Dimension Lab, Hospital de la Santa Creu i Sant Pau, Barcelona, Spain \\
    \small \textsuperscript{2} Department of Information and Communication Technologies, Universitat Pompeu Fabra, Barcelona, Spain \\
    \small \textsuperscript{3} Cardiology Department, Hospital de la Santa Creu i Sant Pau, Barcelona, Spain \\[1ex]
    \small \textsuperscript{*} Corresponding author: \texttt{cesar.acebes@upf.edu}
}

\hypersetup{
    pdftitle={Multiclass Coronary Artery Segmentation},
    pdfsubject={eess.IV, cs.CV, q-bio.QM},
    pdfauthor={César Acebes},
}

\begin{document}
\maketitle
\begin{abstract}
Open-access coronary artery segmentation datasets often lack anatomical fidelity, exhibiting lumen discontinuities and missing clinically standardized regional labeling. These characteristics limit their utility for segment-specific reporting and hemodynamic simulations. We present the MACS-18 (Multiclass Anatomical Coronary Segmentation 18-segment) dataset, which provides continuous, topologically accurate lumen re-annotations for 40 coronary computed tomography angiography (CCTA) volumes from the ASOCA cohort. Ground truth labels were refined to ensure uninterrupted vessel connectivity from the aortic root to distal branches. Regional labeling follows the Society of Cardiovascular Computed Tomography 18-segment (SCCT-18) model, providing 760 segment-level masks across the cohort. A technical validation is included, in which the nnU-Net framework is trained and evaluated on both the original ASOCA annotations and the MACS-18 re-annotations, with volumetric and topological metrics reported globally and across primary, secondary and tertiary segments. The dataset supports development of automated tools for coronary reconstruction, segment-level stenosis localization, and hemodynamic assessment.

\end{abstract}

% keywords can be removed

\section*{Background \& Summary}
Open-access datasets are essential for transparent and reproducible science. In medical image analysis, they serve as the foundation for developing computational methods by facilitating large-scale training and objective benchmarking\cite{Clark2013,Ma_2020_COVID-19_dataset,Wasserthal2023}. By providing a shared reference point, these resources allow different research groups to independently evaluate their algorithms on identical patient cohorts. This comparative benchmarking is a step toward the translation of artificial intelligence (AI) tools into clinical practice.

However, these datasets are frequently limited by small sample sizes, restricted diversity, or sub-optimal annotations\cite{Hofmanninger2020}. Consequently, algorithms may achieve high benchmark scores but fail to generalize clinically. For instance, the Multi-centre, Multi-vendor, and Multi-disease cardiac segmentation (M\&Ms) challenge demonstrated that cardiovascular models trained on single-center data suffer significant performance degradation across different scanner vendors or acquisition protocols\cite{Campello2021}. Furthermore, relying solely on global mean performance metrics is inadequate; this practice obscures regional anatomical weaknesses and provides insufficient evidence of a model's reliability for clinical translation\cite{Christodoulou2024}.

Within cardiovascular imaging, open-access datasets have been central to the progress of automated coronary artery segmentation from coronary computed tomography angiography (CCTA), a task fundamental to the quantitative assessment of coronary artery disease (CAD), the leading cause of morbidity and mortality worldwide\cite{Martin2024}. CCTA provides detailed visualization of the coronary lumen, yet the segmentation of these structures remains inherently challenging due to varying caliber, anatomical complexity, and the presence of imaging artifacts such as noise, motion, and partial volume effects\cite{Pan2021}. These factors frequently result in discontinuities in the segmented lumen or inaccuracies in vessel topology, which limit the downstream applicability of the models in both clinical and computational workflows.

\begin{figure}[h!]
    \centering
    \includegraphics[width=0.91\linewidth]{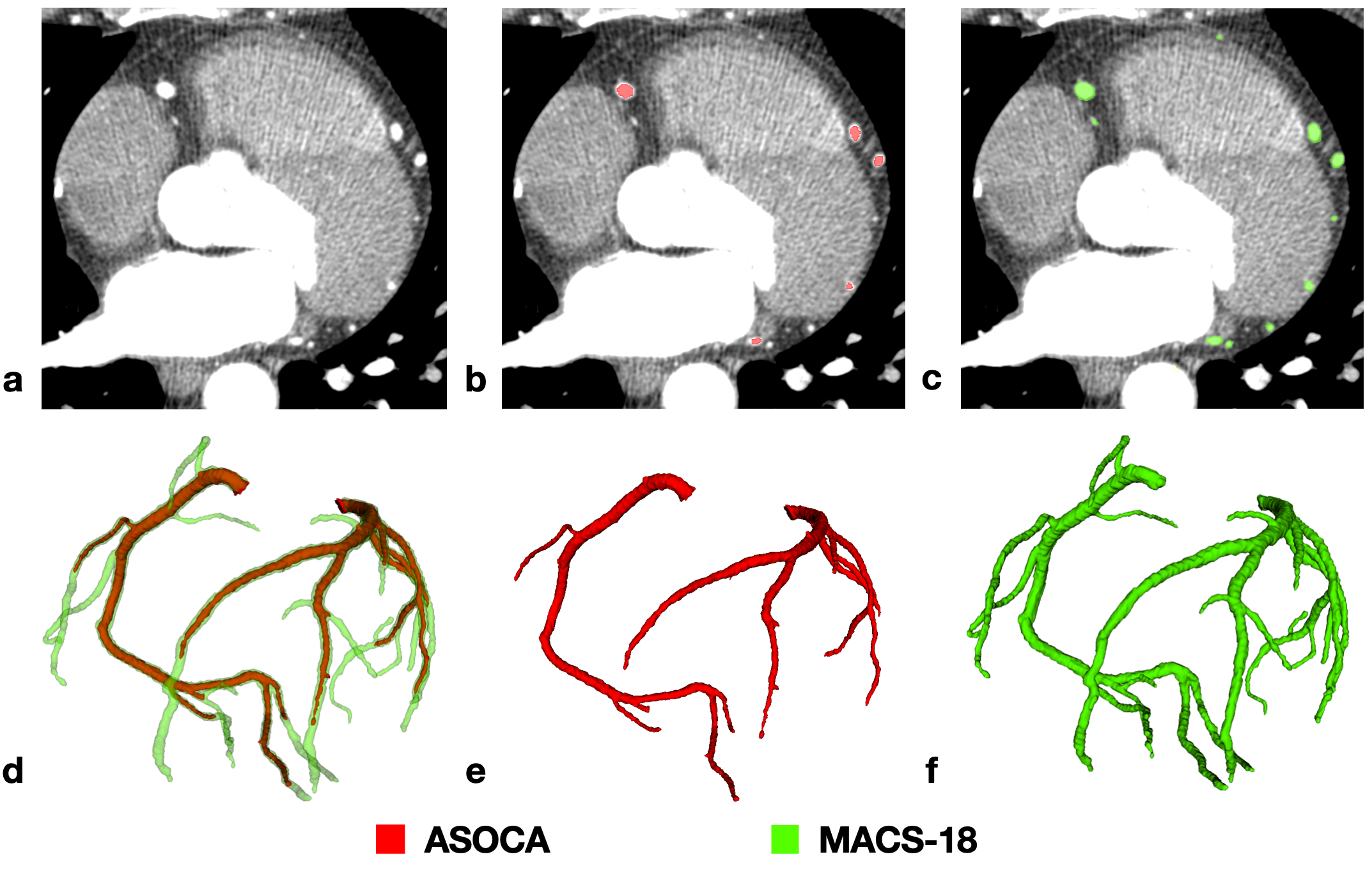}
    \caption{Visual comparison of coronary lumen annotations. (a) raw coronary computed tomography angiography (CCTA) slice, (b) original ASOCA annotation, (c) MACS-18 annotation, (d) Three-dimensional (3D) volume comparison of both annotations, (e) 3D original ASOCA annotation, (f) 3D MACS-18 annotation.}
    \label{fig:F1_1}
\end{figure}

\begin{figure}[h!]
    \centering
    \includegraphics[width=0.91\linewidth]{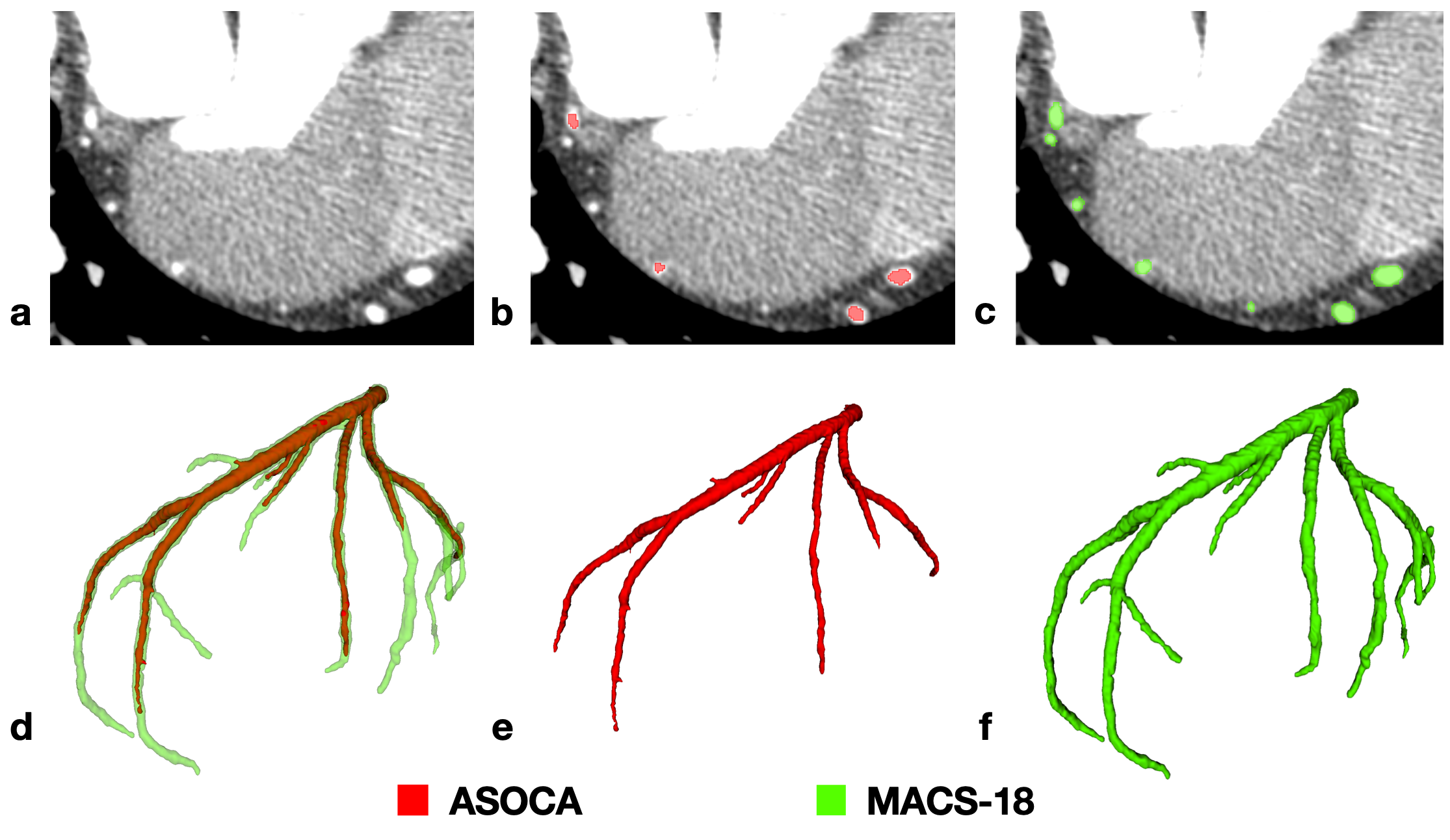}
    \caption{Visual comparison of coronary lumen annotations of the left coronary artery (LCA). (a) raw coronary computed tomography angiography (CCTA) slice, (b) original ASOCA annotation of the LCA, (c) MACS-18 annotation of the LCA, (d) Three-dimensional (3D) volume comparison of both annotations of the LCA, (e) 3D original ASOCA annotation of the LCA, (f) 3D MACS-18 annotation of the LCA.}

    \label{fig:F1_2}
\end{figure}

Datasets such as ASOCA\cite{ASOCA_dataset}, ImageCAS\cite{Zeng2023}, and PCCTA120\cite{Tu2025} have provided a valuable baseline for reproducible research. Rather than adhering to formal clinical standards, they provide a shared data foundation for algorithm training and comparison; their public availability has accelerated progress by allowing fair benchmarking and fostering a unified understanding of segmentation performance across the community. However, the anatomical fidelity and clinical pertinence of these datasets directly determine their translational capacity for diagnostic and research applications. In particular, the Automated Segmentation of Coronary Arteries (ASOCA) dataset provides 40 CCTA scans in its training set with voxel-wise annotations of the full coronary tree and has contributed significantly to automated segmentation benchmarking\cite{Acebes2024,Nannini2024,Zhang2024}, an impact largely driven by the success of its associated challenge\cite{Gharleghi2022}. Nevertheless, ASOCA and similar resources exhibit key limitations that constrain their translational use in clinical and patient-specific modeling:

\begin{itemize}
    \item \textbf{Anatomically unrealistic lumen continuity:} In the studied datasets, distal coronary segments are partially segmented, truncated, or entirely missing. These discontinuities disrupt the natural branching topology of the coronary tree and produce geometries that are inconsistent with true vascular anatomy. As a result, reconstructed models often lack continuous lumen pathways from proximal to distal segments, limiting their clinical interpretability and anatomical realism, as it can be seen in Figures \ref{fig:F1_1} and \ref{fig:F1_2}.

    \item \textbf{Absence of clinically standardized anatomical subdivision:} Existing annotations are typically represented as a single binary mask of the entire coronary lumen without division according to clinically recognized anatomical frameworks, such as the 15-segment model from the American Heart Association (AHA-15\cite{Austen1975}) or the refined 18-segment schema from the Society of Cardiovascular Computed Tomography (SCCT-18\cite{Leipsic2014}). This omission prevents segment-level correlation with diagnostic findings, vessel-specific disease reporting, and the direct application of standardized clinical classification systems such as Coronary Artery Disease - Reporting and Data System (CAD-RADS 2.0\cite{Cury2022}). It also precludes the reporting of regional accuracy metrics, which can mask differences in algorithmic performance in distal segments behind high global mean scores.
       
    \item \textbf{Design optimized for algorithmic benchmarking rather than anatomical fidelity:} The annotation protocols in current datasets were primarily designed for computer-vision and deep-learning pipelines, prioritizing label consistency and computational efficiency over adherence to coronary anatomical detail. Consequently, critical morphological features such as vessel tapering, curvature continuity, and branching topology are often oversimplified or omitted. This results in models that achieve high performance in algorithmic tasks but diverge from the realistic vascular geometry required for clinical translation.

\end{itemize}

To address these limitations, we present the MACS-18 (Multiclass Anatomical Coronary Segmentation 18-segment) dataset, a collection of continuous, topologically accurate, and clinically-oriented lumen labels derived from 40 ASOCA CCTA volumes. Produced through expert manual reannotation, this resource integrates anatomical fidelity with standardized formatting for machine-learning pipelines. The dataset comprises the binary annotations and the standardized SCCT-18 labels of each sample of the ASOCA original training dataset, yielding a total of 760 segment-level masks. 
The dataset has been designed to accurately represent coronary vasculature, preserving anatomical topology while remaining suitable for algorithmic benchmarking and quantitative modeling. Key features are summarized as follows:

\begin{enumerate}
    \item \textbf{Continuous lumen preservation:} All coronary vessels are segmented from the aortic root to the most distal visible branches while maintaining uninterrupted lumen continuity. Manual refinements have been performed and cross-verified by multiple expert observers to correct algorithmic gaps and preserve realistic branching topology. This ensures that the resulting models reflect physiologically coherent arterial trees suitable for both clinical visualization and computational flow simulations.

   \item \textbf{Standardized anatomical division:} The segmented coronary tree is manually subdivided according to the SCCT-18 model. This standardization enables segment-specific quantitative analyses and facilitates direct integration into diagnostic workflows, where coronary findings are routinely reported at the segment level. By incorporating this division, the dataset directly supports the clinical scoring systems established previously, such as CAD-RADS 2.0.

    \item \textbf{Clinically-validated annotations:} All annotations have been produced and reviewed by expert readers following cardiology diagnostic criteria. Annotations have been cross-checked for consistency with coronary anatomy and corrected in regions affected by imaging artifacts or partial volume effects. This process ensures that each label adheres to the morphologic and spatial characteristics expected in diagnostic CCTA interpretation.
\end{enumerate}

Integrating the regional anatomical division into MACS-18 dataset ensures consistency between automated segmentation outputs and clinical reporting conventions. It enables segment-level quantification of stenosis, plaque distribution, and vessel morphology, facilitating direct comparison between algorithmic analyses and radiological interpretations \cite{Cury2022}. Furthermore, standardized anatomical labeling enhances reproducibility and interoperability across clinical, computational, and hemodynamical studies. 
To demonstrate the translational utility of MACS-18, the Technical Validation section reports nnU-Net benchmarks on the full coronary tree and on primary, secondary and tertiary segments, evaluated with volumetric and topological metrics.

All data and derived annotations are released under a Creative Commons Attribution–NonCommercial (CC BY–NC 4.0) license and are publicly available through \url{https://figshare.com/s/c0e667bedb7d762d2bba} \cite{MACS18_dataset}.

\section*{Methods}
 
\subsection*{Ethics statement}

No new patient recruitment or image acquisition was performed for this study. All imaging data used herein were obtained from Automated Segmentation of Coronary Arteries (ASOCA) dataset\cite{ASOCA_dataset} under its research-use terms, and all patient identifiers remain removed in compliance with data protection regulations.

\subsection*{Patient Cohort and Data Source}
Our work is based on previously published and publicly available data from the ASOCA dataset. The ASOCA resource provides anonymized CCTA volumes with corresponding lumen and centerline annotations, originally designed to support algorithmic benchmarking in coronary segmentation.   

\paragraph{Rationale for data reuse.}
The ASOCA dataset was selected due to its widespread use in the field and its status as a benchmark for evaluating coronary artery segmentation methods\cite{Gharleghi2022}. As one of the most commonly adopted datasets for algorithm development, it provides a well-established reference for assessing the performance of segmentation algorithms.
Detailed anatomical subdivisions and preservation of lumen continuity are critical for clinical applications, yet the original ASOCA annotations were designed primarily for algorithmic evaluation and did not include these features.
For this reason, we reprocessed the ASOCA CCTA data to generate a refined version that preserves lumen continuity and adheres to the SCCT-18 model, described in Table \ref{tab:scct18_definitions}.

\subsection*{Imaging Protocol}
All CCTA data used in this work originate from the publicly available ASOCA dataset, based on a foundation of Coronary Atlas dataset\cite{MedranoGracia2016}. Briefly, the original images were obtained using multi-detector CT scanners operating under retrospective electrocardiographic (ECG) gating. Patients received intravenous contrast administration following standard clinical protocols, and heart rate was pharmacologically controlled to approximately 60 beats per minute to minimize motion artifacts. The reconstructed volumes, obtained at late diastole, have an in-plane resolution of 0.3–0.4 mm and a slice thickness of 0.625 mm, allowing detailed visualization of the coronary lumen and its distal branches.

\subsection*{Annotation Procedure}
Coronary lumen annotation was performed manually by two expert readers: a junior analyst and a mid-level specialist with over five years of experience in cardiovascular image processing and anatomy. To ensure methodological consistency across the dataset, all 40 cases were processed using an identical, sequential software pipeline integrating \emph{Materialise Mimics} (version 27.0)\cite{mimics} and \emph{3D Slicer} (version 5.8.1)\cite{slicer}.

The delineation process began at the aortic root and extended continuously through all visible coronary branches down to their most distal segments. The imaging data were first imported into Materialise Mimics, where preliminary masks were generated using threshold-based and region-growing tools. Within the same software environment, the annotators then performed manual three-dimensional refinements to correct for discontinuities or partial volume effects that commonly arise in small-caliber distal vessels. Continuous connectivity between proximal and distal segments was preserved so that each coronary tree maintained a branching topology suitable for downstream computational and clinical applications.

All annotations underwent an internal quality control process involving cross-review by the annotators. Discrepancies were resolved through consensus, and in instances of persistent ambiguity, a senior cardiologist with over 15 years of experience was consulted. Complex regions, typically those affected by motion or blooming artifacts, were systematically revisited with reference to multi-planar reformatted views. Finally, the completed three-dimensional meshes were exported to 3D Slicer to execute the requisite format conversions. The resulting masks form the basis of the continuous, anatomically accurate coronary models provided in the MACS-18 dataset.

\subsection*{Anatomical Division (SCCT-18)}
\label{scct18}

\begin{figure}[h!]
    \centering
    \includegraphics[width=1\linewidth]{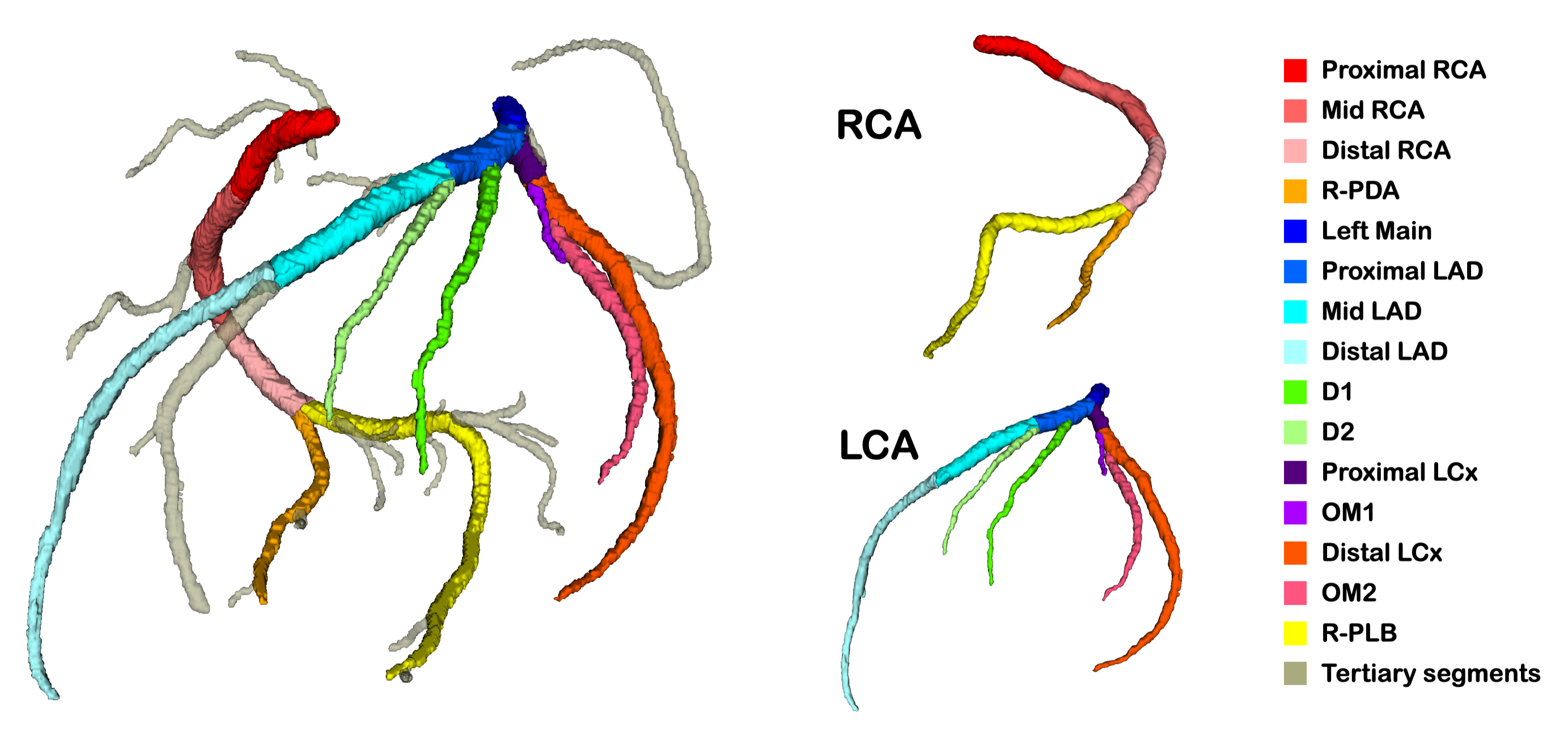}
    \caption{SCCT-18 coronary labeling model as applied to MACS-18. Left image: complete coronary tree, with semitransparent tertiary segments. Center: Right (RCA) and Left (LCA) coronary trees, isolated. Right: legend.}
    \label{fig:F3}
\end{figure}

Following completion of the continuous lumen annotation, each coronary artery was subdivided into its constituent anatomical segments according to the SCCT-18 model\cite{Leipsic2014}, as seen in Figure \ref{fig:F3}. This standard classification provides a clinically interpretable representation of the coronary tree and enables direct comparison with diagnostic findings routinely reported in cardiac imaging practice, including stenosis localization, segment-specific morphometry, and CAD-RADS-compatible reporting.\\
Segment boundaries were determined by identifying reproducible anatomical landmarks on both the reconstructed 3D lumen and the original CCTA images. Rather than relying on arbitrary geometric thresholds, these transitions follow strict clinical guidelines based on bifurcations, specific morphological shifts, and proportional distances. Primary landmarks include major bifurcations, such as the left main bifurcation into the left anterior descending (LAD) and left circumflex (LCx) arteries, or the emergence of major diagonal and obtuse marginal branches. Furthermore, distinct structural shifts, such as the acute margin of the heart, define the boundary between the proximal and medial segments of the right coronary artery (RCA). When discrete bifurcations or flexures are absent, standardized proportional metrics dictate transitions, such as utilizing the midpoint distance to the apex to separate the medial and distal LAD. A description of the anatomical criteria utilized for all 18 segments is detailed in Table \ref{tab:scct18_definitions}.\\
\begin{table}[htbp]
\centering
\caption{Standardized SCCT-18 Anatomical Definitions and Landmarks.}
\label{tab:scct18_definitions}
\renewcommand{\arraystretch}{1.2}
\begin{tabular}{@{} p{2cm} c p{4.5cm} p{7cm} @{}}
\hline
\textbf{Territory} & \textbf{Segment} & \textbf{Anatomical Name} & \textbf{Definition} \\
\hline
\textbf{Right Coronary Artery (RCA)} & 1 & Proximal RCA & Originates at the right coronary ostium and extends to the origin of the first major branch, or one half the distance to the acute margin of the heart. \\
 & 2 & Mid RCA & Extends from the termination of the proximal segment to the anatomical flexure at the acute margin of the heart. \\
 & 3 & Distal RCA & Extends from the acute margin of the heart to the origin of the posterior descending artery. \\
 & 4 & Right Posterior Descending Artery (R-PDA) & Branches from the distal RCA and courses within the posterior interventricular groove. \\
 & 16 & Right Posterolateral Branch (R-PLB) & Branches from the distal RCA posterior to the crux of the heart, supplying the posterolateral left ventricle. \\
\hline
\textbf{Left Main Coronary Artery (LMCA)} & 5 & Left Main & Originates at the left coronary ostium and terminates at the bifurcation into the left anterior descending and left circumflex arteries. \\
\hline
\textbf{Left Anterior Descending (LAD) Artery} & 6 & Proximal LAD & Extends from the termination of the left main artery to the origin of the first major diagonal branch (D1) or the first large septal perforator, whichever is most proximal. \\
 & 7 & Mid LAD & Extends from the termination of the proximal LAD to one half the remaining distance to the left ventricular apex. \\
 & 8 & Distal LAD & Extends from the termination of the mid LAD to the anatomical endpoint at the left ventricular apex. \\
 & 9 & First Diagonal (D1) & The first major lateral branch originating from the LAD. \\
 & 10 & Second Diagonal (D2) & The second major lateral branch originating from the LAD. \\
\hline
\textbf{Left Circumflex (LCx) Artery} & 11 & Proximal LCx & Extends from the termination of the left main artery to the origin of the first obtuse marginal branch (OM1). \\
 & 12 & First Obtuse Marginal (OM1) & The first major lateral branch originating from the LCx, coursing along the obtuse margin. \\
 & 13 & Distal LCx & Extends from the origin of the OM1 to the termination of the vessel. In left dominant systems, it extends to the origin of the left posterior descending artery. \\
 & 14 & Second Obtuse Marginal (OM2) & The second major lateral branch originating from the LCx. \\
 & 15 & Left Posterior Descending Artery (L-PDA) & In left dominant or codominant systems, branches from the distal LCx and courses within the posterior interventricular groove. \\
 & 18 & Left Posterolateral Branch (L-PLB) & In left dominant systems, branches from the distal LCx to supply the posterolateral left ventricle. \\
\hline
\textbf{Ramus Intermedius} & 17 & Ramus Intermedius (RI) & Present only in the anatomical variant of a left main trifurcation, originating between the LAD and LCx and coursing laterally. \\
\hline
\end{tabular}
\end{table}

Each segment was assigned a unique integer label, following the standardized SCCT nomenclature (segments 1 to 18), and verified for anatomical continuity and spatial consistency. Voxels identified as coronary lumen that did not fall within the specific definitions of the 18 principal classes were categorized as "tertiary" segments and assigned a dedicated label of 19. To ensure inter-segment coherence, the labeling process incorporated the full 3D topology of the vessel tree rather than relying solely on axial slices. Segment masks were visually validated to confirm that the division boundaries were orthogonal to the vessel centerline and did not introduce artificial discontinuities.

\section*{Data Record}
The MACS-18 dataset provides the refined voxel-wise lumen and the SCCT-18 segment masks derived from the ASOCA dataset. To respect the original data licensing, the raw CCTA volumes are not redistributed; researchers must access them directly from the original ASOCA repository\cite{ASOCA_dataset}. To ensure seamless integration, all annotation files in MACS-18 utilize the identical case identifiers (Case IDs) as the source data, allowing for one-to-one mapping. Files are provided in open, standardized formats to ensure interoperability. The repository includes:

\begin{itemize} \item \textbf{Voxel-wise lumen masks:} Binary labels delineating the entire topologically continuous coronary tree, stored in NRRD format. \item \textbf{SCCT-18 segment masks:} Multi-label maps assigning integer values (1--18) to each anatomical segment according to the SCCT-18 schema, stored in NRRD format. In addition, value "19" corresponds to tertiary segments. \end{itemize}

Files are organized by case ID, with separate folders for binary and multiclass masks, and the complete inventory of the dataset contents per patient is detailed in Table \ref{tab:dataset_size}.

\begin{table}[ht]
\centering
\caption{Dataset size and content per patient.}
\label{tab:dataset_size}
\begin{tabular}{llll}
\toprule
\textbf{Data type} & \textbf{Format} & \textbf{Per patient} & \textbf{Total} \\
\midrule
Binary lumen masks     & NRRD & 1 & 40\\
Multilabel lumen mask    & NRRD & 1 & 40\\
\bottomrule
\end{tabular}
\end{table}

\section*{Technical Validation}
We quantitatively assessed the accuracy and topological fidelity of MACS-18 clinically-guided annotations in comparison with the baseline ASOCA labels. Performance was evaluated using four complementary metrics categorized by their focus: volumetric accuracy was quantified using the Dice coefficient (Dice) and Recall, while structural fidelity was assessed via the centerline-Dice (clDice) and Topology Recall.

The Dice coefficient quantifies voxel-wise overlap between a predicted segmentation $S_p$ and a reference ground-truth annotation $S_g$, as calculated by equation (\ref{eq:dice}):

\begin{equation}
\mathrm{Dice} = \frac{2 \cdot |S_p \cap S_g|}{|S_p| + |S_g|}.
\label{eq:dice}
\end{equation}

While Dice provides a measure of volumetric agreement, it may underrepresent topological consistency in thin, tubular structures such as coronary arteries, where small misalignments in distal regions can lead to substantial Dice penalties. To complement this, we computed the centerline-Dice metric (clDice\cite{Shit2021}), which integrates volumetric overlap and centerline topology preservation. 

The clDice metric is defined as the harmonic mean between:
\begin{itemize}
    \item Topology Precision, $T_p$: the proportion of the predicted segmentation's centerline lying within the ground truth volume, and
    \item Topology Recall, $T_r$: the proportion of the ground truth centerline lying within the predicted segmentation volume.
\end{itemize}

These parameters are integrated to compute the final topological overlap utilizing equation (\ref{eq:cldice}):

\begin{equation}
\mathrm{clDice} = \frac{2 \cdot T_p \cdot T_r}{T_p + T_r}.
\label{eq:cldice}
\end{equation}

By combining centerline information with volumetric overlap, Dice and clDice jointly capture both volumetric and structural fidelity, providing a robust assessment of segmentation quality in anatomically complex vascular trees.

\subsection*{Algorithmic Baseline}

To facilitate reproducibility and establish a quantitative baseline, we trained standard deep learning models using the \emph{nnU-Net} framework~\cite{Isensee2020}. We established two experimental configurations to explicitly demonstrate the value of our refined annotations: an intra-annotation model trained on the proposed MACS-18 labels, and a cross-annotation baseline trained on the original ASOCA labels. Both models were trained and evaluated using a 5-fold cross-validation strategy on the complete 40-patient cohort, allocating 32 volumes for training and 8 for testing in each fold. We strictly utilized the binary lumen masks as ground-truth targets to establish a fundamental vessel extraction baseline independent of the multi-class SCCT-18 labels. Default \emph{nnU-Net} configurations were adopted without task-specific hyperparameter tuning. During inference, predictions from both models were evaluated against the continuous MACS-18 ground truth to assess true anatomical recovery.

Model performance was evaluated globally on the full coronary tree and locally. For hierarchical performance evaluation, the segmented coronary vasculature was categorized into a three-tier hierarchy. Primary segments comprised the six major proximal vessels: the proximal and mid right coronary artery, the left main coronary artery, the proximal left circumflex artery, and the proximal and mid left anterior descending artery. The remaining twelve segments of the SCCT-18 model were classified as secondary. Finally, any additional branches falling outside these eighteen defined regions were designated as tertiary segments.
All experiments were conducted using PyTorch 2.8 on an NVIDIA RTX A6000 Graphics Processing Unit (GPU). 

The intra-annotation model achieved an average global Dice score of 85.6\% and an average clDice score of 89.1\% (Table \ref{tab:comparison_new_asoca_horizontal}). Performance naturally varied across the anatomical hierarchy. Primary segments achieved excellent tracking scores (Recall: 89.9\%, Topology Recall: 98.8\%), while distal and small-caliber tertiary branches showed reduced accuracy (Recall: 65.9\%, Topology Recall: 77.7\%). This reflects the inherent challenges of segmenting low-contrast and smaller caliber of distal vessels.

\begin{table}[ht]
\centering
\caption{Comparison of segmentation performance between models trained on the MACS-18 dataset (Intra-annotation) and the original ASOCA dataset (Cross-annotation). Metrics include volumetric and topological overlap for the full coronary tree, and recall-based measures across hierarchical vessel levels (Pri: Primary; Sec: Secondary; Ter: Tertiary).}
\label{tab:comparison_new_asoca_horizontal}
\begin{tabular}{lcccccccc}
\toprule
& \multicolumn{2}{c}{\textbf{Whole Tree}} & \multicolumn{3}{c}{\textbf{Recall}} & \multicolumn{3}{c}{\textbf{Topology Recall}} \\
\cmidrule(lr){2-3} \cmidrule(lr){4-6} \cmidrule(lr){7-9}
\textbf{Model} & Dice & clDice & Pri & Sec & Ter & Pri & Sec & Ter \\
\midrule
\textbf{Intra-annotation}    & 85.6 & 89.1 & 89.9 & 78.9 & 65.9 & 98.8 & 90.9 & 77.7 \\
\textbf{Cross-annotation} & 58.9 & 72.7 & 59.3 & 33.0 & 9.2 & 96.2 & 63.0 & 18.3 \\
\bottomrule
\end{tabular}%
\end{table}

\subsection*{Impact of Reannotation on Lumen Continuity}

To isolate the influence of label fidelity on model generalization, we compared the ASOCA-trained cross-annotation model directly against the MACS-18 intra-annotation baseline. When evaluated against the continuous MACS-18 ground truth, the ASOCA-trained model reached a global Dice score of 58.9\% (Table \ref{tab:comparison_new_asoca_horizontal}).

The differences varied across the vessel hierarchy. In primary segments, topology recall remained comparable between annotations (96.2\% for ASOCA versus 98.8\% for MACS-18), indicating that the original annotations capture the central axis of major vessels. Volumetric recall in these same primary segments was lower (59.3\% versus 89.9\%), consistent with the original labels under-segmenting vessel boundaries or truncating proximal segments. Models trained on those labels therefore identify the vessel path but recover a smaller fraction of the lumen volume.

The differences were larger in distal regions: recall for tertiary branches dropped to 9.2\% volumetrically and 18.3\% topologically. These figures are consistent with datasets that lack complete distal vessel delineation introducing biases during training, leading to limited recovery in regions where anatomical continuity is required.

Researchers can directly benchmark their methods against this baseline and are encouraged to report both Dice and clDice metrics to ensure fair and reproducible comparisons across studies.

\section*{Usage Notes}

MACS-18 has been designed for broad usability across clinical, algorithmic, and educational research domains. Potential applications include:

\begin{itemize}
    \item \textbf{Development and benchmarking of automated segmentation algorithms:} The dataset provides anatomically continuous and clinically interpretable ground truth, enabling evaluation at both the global lumen and local segment levels.
    \item \textbf{Training of multiclass segmentation models:} Aligning with emerging standards in vascular analysis (e.g., AortaSeg24\cite{AortaSeg24}, TopCoW\cite{TopCOW24}), MACS-18 supports the training of multiclass frameworks capable of semantic segmentation, moving beyond binary extraction to distinguish individual anatomical segments.
    \item \textbf{Computational fluid dynamics (CFD) simulations:} The provision of continuous and annotated coronary geometries enables frameworks for hemodynamics assessment in the lumen of the coronary arteries with more physiological realism and allowing for an analysis segment-wise.
    \item \textbf{Segment-specific disease analysis:} SCCT-18 labeling facilitates quantitative assessments of plaque burden, stenosis prevalence, and vessel morphology at clinically standardized locations.
    \item \textbf{Medical education and training:} The anatomically validated MACS-18 models support the teaching of coronary anatomy, segmentation validation exercises, and the development of radiology or cardiology simulation environments.
\end{itemize}

To ensure fair benchmarking and reproducibility, researchers are encouraged to utilize the provided training and validation splits. Maintaining the standardized reporting of both volumetric and topological metrics is recommended to preserve consistency across future studies.

\section*{Data Availability}
The derived voxel-wise lumen masks and SCCT-18 segment masks (in NRRD format) are publicly accessible via the project repository at Figshare \url{https://figshare.com/s/c0e667bedb7d762d2bba}\cite{MACS18_dataset}. To comply with the original licensing terms, the raw coronary computed tomography angiography (CCTA) volumes are not redistributed within this repository. Researchers must obtain the source imaging data directly from the ASOCA dataset repository (\url{https://reshare.ukdataservice.ac.uk/855916/})\cite{ASOCA_dataset}. All derived annotation files share identical case identifiers with the source ASOCA data to ensure seamless one-to-one mapping.

\section*{Code Availability}

The custom computational pipeline developed for the processing and evaluation of the MACS-18 dataset is publicly available at \url{https://github.com/cesaracebes/MACS-18}. This repository provides a reproducible framework engineered to handle multilabel three-dimensional medical image segmentations of the coronary tree.

The codebase is structured into a sequential, four-step evaluation pipeline:

\begin{itemize}
    \item \textbf{Segment Binarization:} Extracts individual anatomical labels from the multilabel volumes (SCCT-18 segments and tertiary branches) into independent binary masks.
    \item \textbf{Global 3D Skeletonization:} Computes the morphological centerlines of the complete segmented coronary structure to establish a foundation for topological assessment.
    \item \textbf{Segment-Specific Skeletonization:} Isolates the topological centerlines for each distinct anatomical segment through precise boolean intersection operations with the global skeleton.
    \item \textbf{Automated Evaluation:} Executes an automated assessment utilizing the nnU-Net evaluation framework to benchmark algorithmic predictions against both the volumetric and the skeletonized ground truths.
\end{itemize}

%\bibliographystyle{ieeetr}
%\bibliography{references}

\begin{thebibliography}{99}

\bibitem{Clark2013} 
Clark, K. et al. The Cancer Imaging Archive (TCIA): Maintaining and operating a public information repository. \textit{Journal of Digital Imaging} \textbf{26}, 1045--1057. https://doi.org/10.1007/s10278-013-9622-7 (2013).

\bibitem{Ma_2020_COVID-19_dataset} 
Jun, M. et al. COVID-19 CT lung and infection segmentation dataset. \textit{Zenodo} https://doi.org/10.5281/ZENODO.3757475 (2020).

\bibitem{Wasserthal2023} 
Wasserthal, J. et al. TotalSegmentator: Robust segmentation of 104 anatomic structures in CT images. \textit{Radiology: Artificial Intelligence} \textbf{5}. https://doi.org/10.1148/ryai.230024 (2023).

\bibitem{Hofmanninger2020} 
Hofmanninger, J. et al. Automatic lung segmentation in routine imaging is primarily a data diversity problem, not a methodology problem. \textit{European Radiology Experimental} \textbf{4}. https://doi.org/10.1186/s41747-020-00173-2 (2020).

\bibitem{Campello2021} 
Campello, V. M. et al. Multi-centre, multi-vendor and multi-disease cardiac segmentation: The M\&Ms challenge. \textit{IEEE Transactions on Medical Imaging} \textbf{40}, 3543--3554. https://doi.org/10.1109/tmi.2021.3090082 (2021).

\bibitem{Christodoulou2024} 
Christodoulou, E. et al. Confidence intervals uncovered: Are we ready for real-world medical imaging AI? In \textit{Medical Image Computing and Computer Assisted Intervention - MICCAI 2024} 124--132. https://doi.org/10.1007/978-3-031-72117-5\_12 (2024).

\bibitem{Martin2024} 
Martin, S. S. et al. 2024 Heart disease and stroke statistics: A report of US and global data from the American Heart Association. \textit{Circulation} \textbf{149}. https://doi.org/10.1161/cir.0000000000001209 (2024).

\bibitem{Pan2021} 
Pan, L.-S. et al. Coronary artery segmentation under class imbalance using a U-Net based architecture on computed tomography angiography images. \textit{Scientific Reports} \textbf{11}. https://doi.org/10.1038/s41598-021-93889-z (2021).

\bibitem{ASOCA_dataset} 
Gharleghi, R. et al. Computed tomography coronary angiogram images, annotations and associated data of normal and diseased arteries, 2017-2020. \textit{UK Data Service} https://doi.org/10.5255/UKDA-SN-855916 (2022).

\bibitem{Zeng2023} 
Zeng, A. et al. ImageCAS: A large-scale dataset and benchmark for coronary artery segmentation based on computed tomography angiography images. \textit{Computerized Medical Imaging and Graphics} \textbf{109}, 102287. https://doi.org/10.1016/j.compmedimag.2023.102287 (2023).

\bibitem{Tu2025} 
Tu, R. et al. Mask SAM 3D for coronary artery and plaque segmentation in CCTA images. \textit{International Journal of Computer Assisted Radiology and Surgery}. https://doi.org/10.1007/s11548-025-03536-5 (2025).

\bibitem{Acebes2024} 
Acebes, C., Moustafa, A. H., Camara, O. \& Galdran, A. The centerline-cross entropy loss for vessel-like structure segmentation: Better topology consistency without sacrificing accuracy. In \textit{Medical Image Computing and Computer Assisted Intervention - MICCAI 2024} 710--720. https://doi.org/10.1007/978-3-031-72111-3\_67 (2024).

\bibitem{Nannini2024} 
Nannini, G. et al. A fully automated deep learning approach for coronary artery segmentation and comprehensive characterization. \textit{APL Bioengineering} \textbf{8}. https://doi.org/10.1063/5.0181281 (2024).

\bibitem{Zhang2024} 
Zhang, X. et al. An anatomy- and topology-preserving framework for coronary artery segmentation. \textit{IEEE Transactions on Medical Imaging} \textbf{43}, 723--733. https://doi.org/10.1109/tmi.2023.3319720 (2024).

\bibitem{Gharleghi2022} 
Gharleghi, R. et al. Automated segmentation of normal and diseased coronary arteries - The ASOCA challenge. \textit{Computerized Medical Imaging and Graphics} \textbf{97}, 102049. https://doi.org/10.1016/j.compmedimag.2022.102049 (2022).

\bibitem{Austen1975} 
Austen, W. G. et al. A reporting system on patients evaluated for coronary artery disease. Report of the Ad Hoc Committee for Grading of Coronary Artery Disease, Council on Cardiovascular Surgery, American Heart Association. \textit{Circulation} \textbf{51}, 5--40. https://doi.org/10.1161/01.cir.51.4.5 (1975).

\bibitem{Leipsic2014} 
Leipsic, J. et al. SCCT guidelines for the interpretation and reporting of coronary CT angiography: A report of the Society of Cardiovascular Computed Tomography Guidelines Committee. \textit{Journal of Cardiovascular Computed Tomography} \textbf{8}, 342--358. https://doi.org/10.1016/j.jcct.2014.07.003 (2014).

\bibitem{Cury2022} 
Cury, R. C. et al. CAD-RADS 2.0 - 2022 Coronary Artery Disease-Reporting and Data System. \textit{Journal of Cardiovascular Computed Tomography} \textbf{16}, 536--557. https://doi.org/10.1016/j.jcct.2022.07.002 (2022).

\bibitem{MACS18_dataset}
Acebes, C., Moustafa, A. H., Garcia, M., Galdran, A. \& Camara, O. MACS-18: A multiclass dataset for coronary artery segmentation with standardized regional labels. \textit{Figshare} https://figshare.com/s/c0e667bedb7d762d2bba (2026).

\bibitem{MedranoGracia2016} 
Medrano-Gracia, P. et al. A computational atlas of normal coronary artery anatomy. \textit{EuroIntervention} \textbf{12}, 845--854. https://doi.org/10.4244/eijv12i7a139 (2016).

\bibitem{mimics}
Materialise NV. \textit{Mimics}, version 27.0. Materialise NV, Leuven, Belgium.
\url{https://www.materialise.com/en/medical/mimics-innovation-suite} (2024).

\bibitem{slicer}
Fedorov, A. et al. 3D Slicer as an image computing platform for the Quantitative
Imaging Network. \textit{Magn. Reson. Imaging} 30, 1323--1341.
\url{https://doi.org/10.1016/j.mri.2012.05.001} (2012).

\bibitem{Shit2021} 
Shit, S. et al. clDice - a novel topology-preserving loss function for tubular structure segmentation. In \textit{2021 IEEE/CVF Conference on Computer Vision and Pattern Recognition (CVPR)} 16555--16564. https://doi.org/10.1109/cvpr46437.2021.01629 (2021).

\bibitem{Isensee2020} 
Isensee, F., Jaeger, P. F., Kohl, S. A. A., Petersen, J. \& Maier-Hein, K. H. nnU-Net: a self-configuring method for deep learning-based biomedical image segmentation. \textit{Nature Methods} \textbf{18}, 203--211. https://doi.org/10.1038/s41592-020-01008-z (2020).

\bibitem{AortaSeg24} 
Imran, M. et al. Multi-class segmentation of aortic branches and zones in computed tomography angiography: The AortaSeg24 challenge. Preprint at https://arxiv.org/abs/2502.05330 (2025).

\bibitem{TopCOW24} 
Yang, K. et al. Benchmarking the CoW with the TopCoW challenge: Topology-aware anatomical segmentation of the Circle of Willis for CTA and MRA. Preprint at https://arxiv.org/abs/2312.17670 (2023).

\end{thebibliography}

\section*{Author Contributions}
\begin{itemize}
    \item Conceptualization: C.A., O.C., A.G.;
    \item Data curation: C.A;
    \item Annotation: C.A., M.G.;
    \item Validation: A.M.;
    \item Original draft: C.A.;
    \item Review: C.A., A.M., M.G., O.C., A.G..
\end{itemize}

\section*{Competing Interests}
The authors declare no competing interests.

\subsection*{Funding}
We acknowledge the support of the Spanish Ministry of Economy and Competitiveness and the Retos Investigación project (PID2022-143239OB-I00), as well as grant RYC2022-037144I to A.G., funded by MCIN/AEI/10.13039/501100011033 and cofinanced by FSE+.
\end{document}